\documentclass[sigconf]{aamas}

\usepackage{balance} % for balancing columns on the final page
 
\usepackage[acronyms,nonumberlist,nopostdot,nomain,nogroupskip]{glossaries}
\usepackage{xspace}
\usepackage{booktabs} % for the results tables (see commented templates in Sec. 5)
\usepackage{algorithm}
\usepackage{algorithmic}
 
\newcommand{\FW}{2CWAIL\xspace}
 
\newboolean{showcomments}
\setboolean{showcomments}{false}   % <-- set to false before submitting
\newcommand{\ma}[1]{\ifthenelse{\boolean{showcomments}}{\textcolor{blue}{\textbf{[MA: #1]}}}{}}
\newcommand{\fr}[1]{\ifthenelse{\boolean{showcomments}}{\textcolor{red}{\textbf{[FR: #1]}}}{}}
\newcommand{\ml}[1]{\ifthenelse{\boolean{showcomments}}{\textcolor{purple}{\textbf{[ML: #1]}}}{}}
 
\newacronym{il}{IL}{Imitation Learning}
\newacronym{gail}{GAIL}{Generative Adversarial Imitation Learning}
\newacronym{idm}{IDM}{Inverse Dynamics Model}
\newacronym{lfd}{LfD}{Learning from Demonstration}
\newacronym{lfo}{LfO}{Learning from Observation}
\newacronym{mdp}{MDP}{Markov Decision Process}
\newacronym{2iwil}{2IWIL}{}
\newacronym{icgail}{IC-GAIL}{}
\newacronym{pngail}{PN-GAIL}{}
\newacronym{mse}{MSE}{Mean Squared Error}
\newacronym{mlp}{MLP}{Multilayer Perceptron}
\newacronym{2cwail}{2CWAIL}{Cross-domain Confidence Weighted Adversarial Imitation Learning}
\newacronym{kl}{KL}{Kullback--Leibler}
\newacronym{trpo}{TRPO}{Trust Region Policy Optimization}
\newacronym{ai}{AI}{Artificial Intelligence}
\newacronym{sota}{SOTA}{state-of-the-art}

\providecommand{\triangleq}{\mathrel{:=}}
\usepackage{hyperref}
\usepackage{orcidlink}

\makeatletter
\gdef\@copyrightpermission{
  \begin{minipage}{0.2\columnwidth}
   \href{https://creativecommons.org/licenses/by/4.0/}{\includegraphics[width=0.90\textwidth]{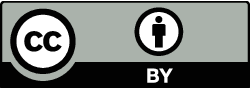}}
  \end{minipage}\hfill
  \begin{minipage}{0.8\columnwidth}
   \href{https://creativecommons.org/licenses/by/4.0/}{This work is licensed under a Creative Commons Attribution International 4.0 License.}
  \end{minipage}
  \vspace{5pt}
}
\makeatother
 
\setcopyright{ifaamas}
\acmConference[AAMAS 2027]{Proc.\@ of the 26th International Conference
on Autonomous Agents and Multiagent Systems (AAMAS 2027)}{3--7 May 2027}{Hanoi, Vietnam}{M.~Baldoni, F.~Fang, W.~Yeoh, N.~Yorke-Smith (eds.)}
\copyrightyear{2027}
\acmYear{2027}
\acmDOI{}
\acmISBN{}
 
\submissionType{Research Paper Track}
 
\title{\FW: Disentangling Suboptimality from Dynamics Mismatch in Cross-Domain Imitation Learning} 
 
\author{Ngoc Minh Luu}
\affiliation{
  \institution{Northeastern University}
  \city{Boston, MA}
  \country{United States}}
\email{luu.min@northeastern.edu}
 
\author{Mohammad Abdi}
\affiliation{
  \institution{Northeastern University}
  \city{Boston, MA}
  \country{United States}}
\email{abdi.mo@northeastern.edu}

 \author{Minh-Duong Nguyen}
\affiliation{
  \institution{Center of AI Research, VinUniversity}
  \city{Hanoi}
  \country{Vietnam}}
\email{duong.nm2@vinuni.edu.vn}

 \author{Nathaniel D. Bastian}
\affiliation{
  \institution{Syracuse University}
  \city{Syracuse, NY}
  \country{United States}}
\email{ndbastia@syr.edu}
 
\begin{abstract}
\gls{il} usually assumes demonstrations that are optimal, action-labelled, and generated in the same domain as the learner. We study the setting in which all three assumptions fail at once: suboptimal, action-free demonstrations collected in a source domain whose transition dynamics differ from the learner's. Existing confidence-based methods use source-quality information to reweight imperfect demonstrations. Such information alone does not establish whether a source transition is compatible with target dynamics, motivating an additional target-compatibility signal. We propose \gls{2cwail}, a unified framework with three components: (i) a cycle-consistent latent alignment module that maps source expert observations into the target latent space without paired data; (ii) an \gls{idm} that recovers proxy actions in the target domain, enabling imitation without expert actions; and (iii) a cross-domain confidence weighting scheme that adjusts supplied or predicted source-confidence scores using the \gls{kl} divergence between learned transferred and target transition models, and reweights the \gls{gail} objective accordingly. Extensive experiments on continuous-control benchmarks with imperfect demonstrations demonstrate that \FW consistently outperforms existing confidence-based \gls{il} methods, both within the source domain and under cross-domain transfer.

\end{abstract}
 
 
\newcommand{\BibTeX}{\rm B\kern-.05em{\sc i\kern-.025em b}\kern-.08em\TeX}
 
\begin{document}
 
\maketitle

\section{Introduction}
\gls{il} enables agents to learn tasks by imitating expert demonstrations rather than relying on hand-crafted reward functions~\cite{IG-fail-icml2019,IG-IL-IEEEsurvey2024,IG-ild-cvpr2023}. It plays an important role in embodied robotics~\cite{IG-AMP-ACM2021, ECCV-qin2022dexmv, hoang2026diffusion}, autonomous driving~\cite{IG-motionaug-CVPR2022, ECCV-chuang2022resolving}, and embodied \gls{ai}~\cite{IG-Embodiedocc-iccv2025, nguyen2026amode, nguyen2026predictive}, where reward signals are costly to collect and observations are uncertain. Recent \gls{il} work has demonstrated strong performance in learning policies that closely match expert behavior~\cite{IG-robotskill-icra2020, IG-DVK-icra2025, IG-D4RL-nips2022}.
 
\begin{figure}[t]
  \centering
   \includegraphics[width=1\linewidth]{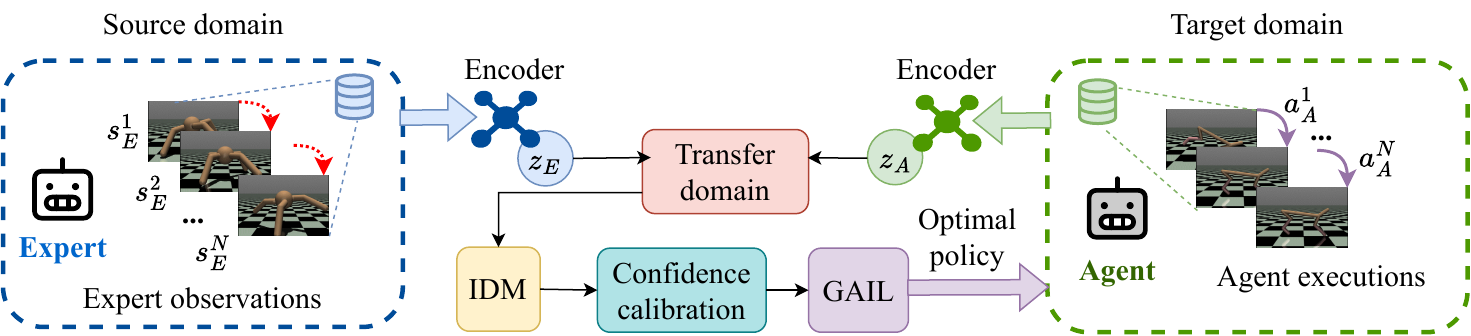}
   \caption{\textit{Overview of \FW}. Action-free source observations and action-labelled target transitions are encoded and aligned in a common latent space. A target-trained \gls{idm} infers proxy actions for the transferred source transitions. Source-quality confidence and estimated transition-model disagreement determine the weights used in the adversarial imitation objective. The \textbf{\textcolor{red}{red dashed line}} denotes a source transition without an observed action, while the \textbf{\textcolor{purple}{purple line}} denotes a target transition with an observed action.
}
\label{fig:overview}
\end{figure}
 
\noindent \textbf{Existing Settings.}~
While \gls{lfd} studies assume that the \gls{il} agent has access to full expert demonstrations~\cite{EW-ceil-nips2023,EW-flair-corl2023, EW-1shotIL-nips2017, EW-compiler-nips2023, EW-lasil-cvpr2024}, a more realistic setting is when demonstrations do not include the corresponding optimal actions (states only)~\cite{EW-difo-nips2024,EW-mobile-nips2021,EW-xdio-icml2021, EW-dilo-corl2024} -- known as \gls{lfo} in the literature. This setting makes policy recovery more challenging, as multiple actions can lead to the same observed state change~\cite{EW-lfosur-ijcai2019}. Another prevalent setting in \gls{il} is when the expert and the agent act in different domains; the domain shift may stem from differences in environments, embodiments, observations, or configurations~\cite{DA-DAIL-ICML2020, EW-LfO-Task-relevant_NIPS2022, EW-gwil-iclr2022}. In yet another setting, expert demonstrations suffer from imperfection~\cite{EW-2025restoring, EW-leverage-ICML2024, EW-prinql-nips2024, EW-ollie-icml2024, RW-DPIL-icml2024}, arising from noisy sensors, human inconsistency, hardware errors, or suboptimal control strategies~\cite{EW-taxonomies-2022, EW-2021learning, EW-inconsist-aaai2023}. Each of these conditions destabilizes the adversarial \gls{il} objective, and the policy feedback derived from the discriminator becomes unreliable when observation and transition distributions diverge.
 
\noindent \textbf{Limitations of Existing Work.}~
% To handle imperfect or noisy demonstrations, \gls{sota} confidence-based approaches such as \gls{2iwil}~\cite{SUB-wu2019imitation}, \gls{icgail}~\cite{SUB-wu2019imitation}, and \gls{pngail}~\cite{EW-pngail-iclr2025} extend the adversarial imitation framework by explicitly leveraging both optimal and non-optimal risks.
Confidence-based methods such as \gls{2iwil}~\cite{SUB-wu2019imitation} and \gls{icgail}~\cite{SUB-wu2019imitation} use confidence information to
learn from imperfect demonstrations, while \gls{pngail}~\cite{EW-pngail-iclr2025} explicitly incorporates non-optimal information into adversarial imitation. These approaches motivate distinguishing high-quality behavior from the observed mixture of demonstrations. However, a confidence score describing source-policy quality does not, by itself, establish whether the target agent can realize a source transition. Cross-domain \gls{lfo} methods already address the combination of domain mismatch and missing action labels~\cite{EW-xdio-icml2021,EW-LfO-Task-relevant_NIPS2022}. Our focus is on additionally accounting for imperfect source demonstrations using confidence annotations available on only a subset of the source data. The three challenges interact. Without source action labels, the learner must infer target actions from observed transitions. Under domain mismatch, a transition generated by a high-quality source policy may nevertheless be incompatible with target dynamics. Conversely, a transition may be feasible in the target domain but originate from a suboptimal source policy. Source quality and target compatibility therefore provide different information, motivating a framework that considers both when weighting transferred demonstrations.

\noindent
\textbf{Proposed Approach.}~
We propose \FW for learning from suboptimal, action-free demonstrations under source--target mismatch. As illustrated in Figure~\ref{fig:overview}, latent transition alignment provides a common representation for source and target observations, while a target-trained \gls{idm} supplies proxy actions for transferred source transitions. A cross-domain confidence weighting mechanism then combines source-quality information with estimated target compatibility to determine the contribution of each transferred sample to the \gls{gail} objective. The framework requires action-labelled target transitions and
confidence annotations on a subset of the source data, but does not require source action labels or paired observations across domains.
The contributions are summarized as follows:
\begin{itemize}
    \item
    \textbf{A framework for the joint setting.} We develop \FW to combine latent transition alignment, target-domain proxy-action recovery, and confidence weighting for imitation from suboptimal, action-free source demonstrations under domain mismatch.
    \item
    \textbf{Divergence-based confidence adjustment.} We introduce a weighting rule that adjusts source-quality confidence using the \gls{kl} divergence between learned target and transferred transition models. For a fixed source confidence, the rule assigns a lower score to transitions with greater estimated disagreement, incorporating a target-compatibility signal into the adversarial imitation objective.
    \item
    \textbf{Evaluation of the framework and its components.} We evaluate \FW on six Gymnasium continuous-control tasks, including five source-to-target transfer pairs, and compare it with confidence-based imitation baselines. Component ablations assess the effects of latent alignment, proxy-action recovery, and divergence-based weighting under a fixed training budget, distinguishing the performance of the complete framework from the incremental effect of the confidence adjustment.
\end{itemize}
\section{Related Work}
 
\noindent\textbf{Imitation Learning.}~Traditional \gls{il} recovers expert behavior without reward supervision~\cite{IG-fail-icml2019,IG-IL-IEEEsurvey2024}. Adversarial \gls{il} approaches such as \gls{gail}~\cite{GAIL-ho2016generative} and its extensions~\cite{IG-robotskill-icra2020,IG-DVK-icra2025,IG-D4RL-nips2022} achieve strong performance in continuous control and vision-driven domains including robotics~\cite{IG-AMP-ACM2021} and autonomous driving~\cite{IG-motionaug-CVPR2022,IG-trafficsim-cvpr2021}. However, these methods require (i) expert action labels and (ii) aligned transition dynamics between expert and agent -- assumptions rarely satisfied in practice.
 
\noindent\textbf{Learning from Observation.}~\gls{lfo} removes the need for expert actions by inferring control directly from state transitions~\cite{EW-lfosur-ijcai2019,LfO-torabi2018behavioral}. Extensions leverage inverse dynamics disagreement~\cite{LfO-minimizing-inverse-dynamics-disagreement-NIPS2019}, model-based inference~\cite{EW-mobile-nips2021}, diffusion-based \gls{lfo}~\cite{EW-difo-nips2024}, and offline observation-only \gls{il}~\cite{EW-dilo-corl2024}. These methods implicitly assume that inferred actions reliably reflect true expert controls, which breaks under transition dynamics mismatch~\cite{C-LfO-Transition-dynamic-mismatch-ICLR2020,C-LfO-Transition-model-disparity-ICLR2022,LfO-Learning-to-act-ICLR-2024}: under domain shift, action inference from state transitions becomes ambiguous and unstable.
 
\noindent\textbf{Suboptimal Demonstrations.}~A separate line of work enables \gls{il} from imperfect or noisy demonstrations using importance weighting or confidence estimation, including \gls{icgail}~\cite{SUB-wu2019imitation}, DWBC~\cite{EW-dwbc-icml2022}, DemoDICE~\cite{EW-2022DemoDICEOIA}, and \gls{pngail}~\cite{EW-pngail-iclr2025}. These frameworks downweight unreliable samples and improve robustness \emph{within a single domain}~\cite{EW-2021learning,EW-prinql-nips2024}. For cross-domain imitation, source-demonstration quality and target compatibility are distinct considerations: a confidence score describing the quality of source behavior does not by itself establish whether the corresponding transition is compatible with target dynamics. This motivates complementing source-quality confidence with a target-compatibility signal when weighting transferred demonstrations.

\noindent\textbf{Cross-Domain Demonstrations.}~Cross-domain \gls{il} transfers demonstrations across domains by learning invariant feature spaces~\cite{DA-gupta2017learning,DA-stadie2017third,DA-liu2018imitation,nguyen2025federated,do2025domain}, task-relevant embeddings~\cite{EW-LfO-Task-relevant_NIPS2022}, or optimal-transport mappings~\cite{EW-gwil-iclr2022}; recent methods also address partial domain mismatch~\cite{EW-xdio-icml2021,C-LfO-Out-of-dynamics-CoRL2023,nguyen2026learning}. These research directions overlap with \gls{lfo}. For example, ~\cite{EW-xdio-icml2021} learns cross-domain correspondences from unpaired, state-only source trajectories using cycle-consistency constraints. ~\cite{EW-LfO-Task-relevant_NIPS2022} learns task-relevant embeddings to support imitation across different domains. These studies establish representation transfer as an important component of cross-domain imitation. Our focus is on additionally incorporating source-quality confidence when weighting transferred demonstrations, while accounting for estimated disagreement with target transition dynamics.

In summary, prior work addresses overlapping aspects of imitation from imperfect demonstrations, learning from observations, and cross-domain transfer. In particular, cross-domain \gls{lfo} already combines domain mismatch with the absence of expert action labels~\cite{EW-xdio-icml2021}. We study this setting with the additional challenge of heterogeneous source-demonstration quality and confidence annotations available for only a subset of the source data. \FW combines latent transition alignment and target-domain proxy-action recovery with a weighting rule that incorporates both source-quality confidence and estimated target transition-model disagreement.

\section{Problem Formulation}\label{sec:demonstration_confidence}

In the source domain, the expert acts in a \gls{mdp} and provides action-free demonstrations $\mathcal{D}_{E}=\{(s_{E,i},s'_{E,i})\}_{i=1}^{N_e}$, where $s_{E}$ and $s'_{E}$ denote the expert's current and next state. A small subset of $\mathcal{D}_E$ is annotated with confidence scores $r_{E}$ obtained during pretraining. In the target domain, the agent provides full trajectories $\mathcal{D}_{A}=\{(s_{A,i}, a_{A,i}, s'_{A,i})\}_{i=1}^{N_a}$.

Source and target observation and action spaces may differ in dimension; domain-specific encoders map observations into a common $d$-dimensional latent space, and the target-domain \gls{idm} outputs actions in the target action space. The objective is to learn an optimal target policy $\pi^\star_A$ despite domain shift and demonstration suboptimality.

Following the partial-confidence setting of~\cite{SUB-wu2019imitation}, we divide the source data into a confidence-labelled subset and an unlabelled subset:
\[
\begin{aligned}
\mathcal D_E^c
=
\{(s_{E,i},s'_{E,i},r_{E,i})\}_{i=1}^{n_c}, \quad
\mathcal D_E^u
=
\{(s_{E,j},s'_{E,j})\}_{j=1}^{n_u}.
\end{aligned}
\]
Here, $n_c+n_u=N_e$, and $\mathcal D_E=\mathcal D_E^c\cup\mathcal D_E^u$, with confidence annotations attached where available. The term \emph{unlabelled} refers to the absence of confidence annotations; source actions are unavailable in both subsets.

\noindent
\textbf{Meaning of source confidence.}~In the idealized mixture model, the labels $+1$ and $-1$ indicate that a sample was generated by the optimal and non-optimal source-policy components, respectively. Let $\alpha=\Pr(+1)$ denote the mixture proportion. The ideal interpretation of the state-based confidence is $r_E(s_E)=p(+1\mid s_E)$. Thus, confidence describes source-policy membership, rather than an environment reward or the feasibility of a transition in the target domain.

Let $p_E(s_E)$ denote the normalized state distribution of the source mixture. Bayes' rule gives
$$
p_E(s_E\mid +1)
=
\frac{r_E(s_E)p_E(s_E)}{\alpha},
$$
where $p_E(s_E\mid +1)$ is the state distribution of the optimal source-policy component; this identity motivates confidence weighting when $r_E$ is the exact posterior. It concerns source-state distributions and does not by itself establish exact recovery of transition distributions or target-policy optimality. In the experiments, the designated expert component is represented by a trained reference policy and accounts for one quarter of the source dataset.

\noindent \textbf{Supplied and predicted confidence.}~ The exact posterior is unavailable in implementation. We retain the notation $r_E$ for the practical confidence estimate and use $r_{E,i}$ for the score associated with the $i$-th source transition. In our experiments, a pretrained classifier generates the scores supplied on $\mathcal D_E^c$. A confidence predictor uses the available annotations to estimate scores for $\mathcal D_E^u$.
Consequently, every source transition entering the confidence-weighted imitation objective has a supplied or predicted score. These scores may contain estimation error and are not assumed to equal the ideal posterior exactly.

The joint distribution of labelled source transitions and their confidence scores is written as
\[
q_E(s_E,s'_E,r_E)
=
p_E(s_E,s'_E)\,
p(r_E\mid s_E,s'_E),
\]
where $p_E(s_E,s'_E)$ denotes the source transition distribution and $p(r_E\mid s_E,s'_E)$ describes the annotation process. This annotation distribution need not provide exact posterior values.

\noindent \textbf{Role in target-policy learning.}~The target dataset $\mathcal D_A$ contains observed actions and supports learning the target inverse dynamics and transition models. Its transitions need not be optimal, and we do not require source-quality confidence labels for these target data. Source confidence alone does not determine whether a transferred transition is compatible with target dynamics. The weighting mechanism in Section~\ref{sec:conf-design-ref} therefore combines the practical source score $r_E$ with estimated transition-model disagreement to obtain $\hat r_A$. The adjusted score is then normalized to produce $w_{\mathrm{conf}}$, the weight used in the adversarial imitation objective.

\section{Method}
Figure~\ref{fig:overview} summarizes the \FW training pipeline. We first encode source and target observations and learn bidirectional latent adapters using cycle consistency and transition-level adversarial objectives. These adapters map source observation pairs into the target latent space without requiring paired observations across domains. Next, an \gls{idm} trained on action-labelled target transitions predicts proxy target actions for the transferred source pairs. The resulting latent transition tuples provide the action information required by the imitation discriminator. Finally, we fit conditional transition models to the target and transferred data and use their \gls{kl} divergence to adjust the source confidence scores. Observed confidence annotations are used for the labelled source subset, while predicted scores are used for the unlabelled subset. The adjusted scores are normalized within each mini-batch and weight the transferred expert term in the adversarial objective. The discriminator then supplies a surrogate reward for training the target policy.
\begin{figure}[t]
\begin{center}
\centerline{\includegraphics[width=\linewidth]{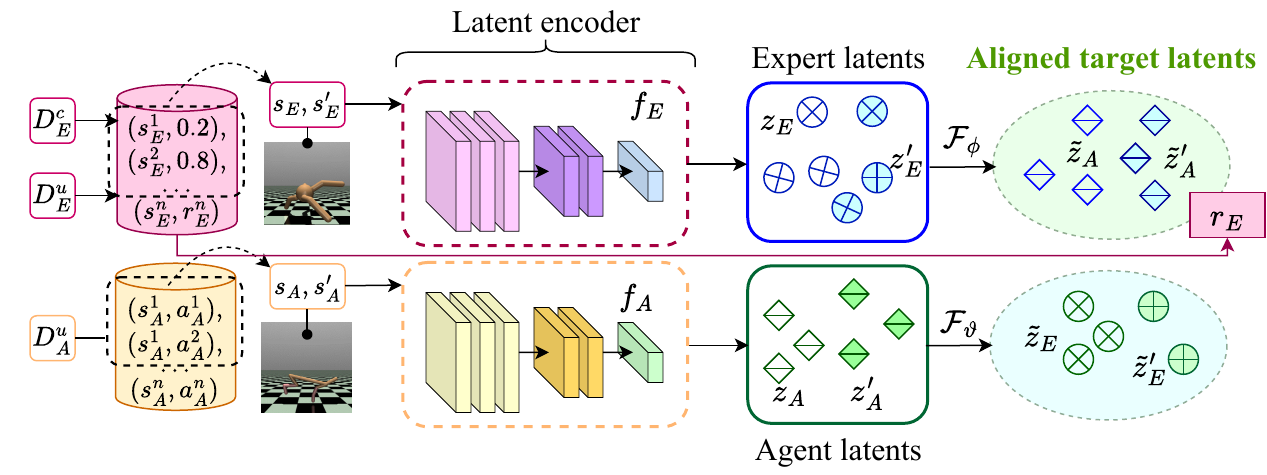}}
\caption{Transfer domain module. \FW uses encoders $f_{E}$ and $f_{A}$ that map expert and agent observations, respectively, into the latent space. The process begins by encoding both expert and agent trajectories to obtain latent features, i.e., $z_{E} = f_{E}(s_{E})$, $z_{A} = f_{A}(s_{A})$, and then transfers latents from the expert source domain to the agent target domain, $(\tilde z_{A}, \tilde z'_{A}) = (\mathcal{F}_{\phi}(z_{E}), \mathcal{F}_{\phi}(z'_{E}))$.}
\label{fig:LA}
\end{center}
\end{figure}
\FW comprises three modules: a domain latent space, a target proxy-action recovery module, and a cross-domain confidence weighting mechanism. First, \FW embeds both expert and agent demonstrations into a latent space, and aligns the representations so that source expert transitions can be transferred to the target domain. Second, an \gls{idm} infers proxy actions in the target domain from the aligned representations, which is what allows \FW to operate in an action-free setting; the recovered actions are inserted into the tuple of consecutive latents to form transferred transitions. Third, the expert confidence scores are calibrated using the \gls{kl} divergence between the transferred and the true agent transition distributions. The calibrated weights enter an adversarial objective, from which we recover a reward function consistent with expert behavior. At rollout time, the learned policy acts directly in the target environment without paired demonstrations or aligned domains.
 
\subsection{Domain Transfer in Latent Space}\label{sec:latent-ref}
 
To address the domain-shift challenge, we map transitions from the source domain onto the target domain, as shown in Figure~\ref{fig:LA}. We first map raw states from the expert and agent domains into a common $d$-dimensional latent space using encoders $f_E : \mathcal{D}_E \rightarrow \mathcal{Z}_E \subseteq \mathbb{R}^d$ and $f_A : \mathcal{D}_A \rightarrow \mathcal{Z}_A \subseteq \mathbb{R}^d$:
\begin{align}\label{eq:encoders}
    z_{E} = f_{E}\left(s_{E}\right),\quad z_{A} = f_{A}\left(s_{A}\right),
\end{align}
where $s_{E} \in \mathcal{D}_{E}$, $s_{A} \in \mathcal{D}_{A}$, and $z_{E} \in \mathcal{Z}_{E}$, $z_{A} \in \mathcal{Z}_{A}$ are the corresponding latent embeddings. We then learn a latent adapter $\mathcal{F}_{\phi}: \mathcal{Z}_{E} \rightarrow \mathcal{Z}_{A} \subseteq \mathbb{R}^d$ that projects expert latents into the agent latent space:
\begin{align}\label{eq:adapter}
\tilde{z}_{A}=\mathcal{F}_{\phi}\left(z_{E}\right), \quad \tilde{z}'_{A}=\mathcal{F}_{\phi}\left(z'_{E}\right).
\end{align}
To make the mapping meaningful across domains, we require cycle consistency: transforming a latent from one domain to the other and back should recover the original. We therefore introduce an inverse adapter $\mathcal{F}_{\vartheta}: \mathcal{Z}_{A} \rightarrow \mathcal{Z}_{E} \subseteq \mathbb{R}^d$,
\begin{align}\label{eq:inv-adapter}
\tilde{z}_{E}=\mathcal{F}_{\vartheta}\left(z_{A}\right), \quad \tilde{z}'_{E}=\mathcal{F}_{\vartheta}\left(z'_{A}\right),
\end{align}
and optimize the cycle-consistency loss
\begin{align}\label{eq:cs-loss}
    \mathcal{L}_{\mathrm{cs}} = &\big\| \mathcal{F}_{\vartheta}\!\left(\mathcal{F}_{\phi}(z_{E})\right) - z_{E} \big\|_2^2 + \big\| \mathcal{F}_{\phi}\!\left(\mathcal{F}_{\vartheta}(z_{A})\right) - z_{A} \big\|_2^2 .
\end{align}
After training, expert transitions $(z_{E}, z'_{E})$ are mapped into the agent latent space as
\begin{align}\label{eq:trans-obs}
    \left(\tilde z_{A}, \tilde z'_{A}\right)=\left(\mathcal{F}_{\phi}\left(z_{E}\right), \mathcal{F}_{\phi}\left(z'_{E}\right)\right).
\end{align}
 
Cycle consistency constrains $\mathcal{F}_{\phi}$ and $\mathcal{F}_{\vartheta}$ to be mutually invertible, but any invertible pair satisfies \eqref{eq:cs-loss}, so it does not by itself pin down a semantically meaningful correspondence. We therefore add a transition-level adversarial objective that matches the distribution of transferred expert latent transitions to that of agent latent transitions. With a latent-transition discriminator $D_{\psi}$,
\begin{align}\label{eq:adv-fwd}
\min_{\mathcal{F}_{\phi}}\max_{\psi}\;
&\mathbb{E}_{(z_A,z'_A)\sim\mathcal{Z}_A}\!\left[\log D_{\psi}(z_A,z'_A)\right] \notag\\
&+\;\mathbb{E}_{(z_E,z'_E)\sim\mathcal{Z}_E}\!\left[\log\!\big(1-D_{\psi}(\mathcal{F}_{\phi}(z_E),\mathcal{F}_{\phi}(z'_E))\big)\right],
\end{align}
and symmetrically, with a discriminator $D_{\xi}$ in the expert latent space,
\begin{align}\label{eq:adv-rev}
\min_{\mathcal{F}_{\vartheta}}\max_{\xi}\;
&\mathbb{E}_{(z_E,z'_E)\sim\mathcal{Z}_E}\!\left[\log D_{\xi}(z_E,z'_E)\right] \notag\\
&+\;\mathbb{E}_{(z_A,z'_A)\sim\mathcal{Z}_A}\!\left[\log\!\big(1-D_{\xi}(\mathcal{F}_{\vartheta}(z_A),\mathcal{F}_{\vartheta}(z'_A))\big)\right].
\end{align}
We write $\mathcal{L}_{\mathrm{adapt}}$ for the sum of \eqref{eq:adv-fwd} and \eqref{eq:adv-rev}. Together with \eqref{eq:cs-loss} this rules out invertible maps that carry expert transitions off the agent transition manifold: a degenerate adapter satisfies cycle consistency but is rejected by $D_{\psi}$. Alignment is further constrained by the target-grounded \gls{idm}, since a transferred latent pair must admit a predictable target action. These are practical constraints on degenerate solutions; we make no identifiability claim.
 
\subsection{Recover Proxy Actions in Target Domain}\label{sec:idm-ref}
\begin{figure}[t]
\begin{center}
\centerline{\includegraphics[width=0.9\linewidth]{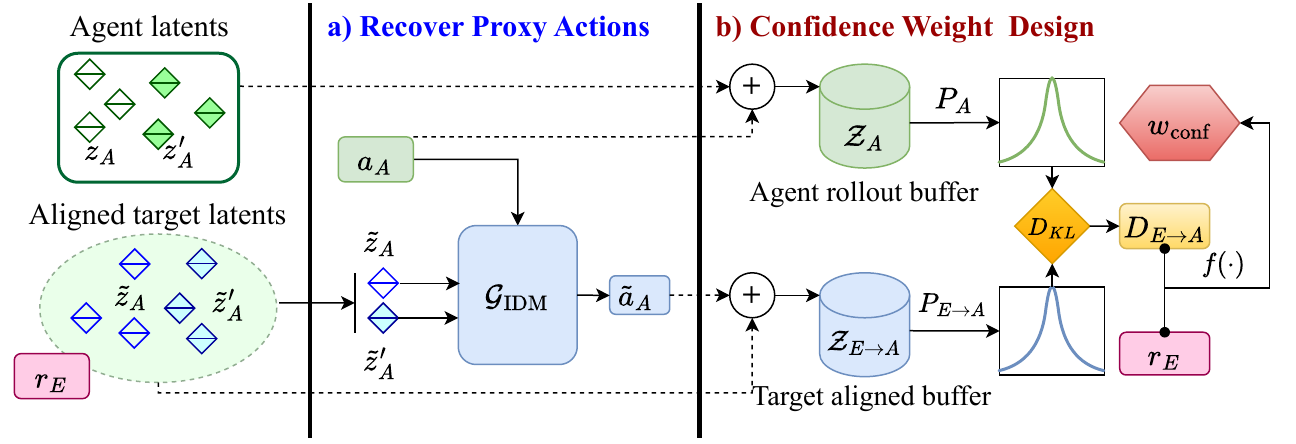}}
\caption{The \gls{idm} recovers the proxy action $\tilde a_{A}$ (left), and the cross-domain confidence weight mechanism (right).}
\label{fig:IDM}
\end{center}
\end{figure}
 
Figure~\ref{fig:IDM}(a) presents the process of recovering proxy actions in the target domain. From $(\tilde z_{A}, \tilde z'_{A})$, the \gls{idm} approximates the inverse of the environment's transition dynamics:
 \begin{align}\label{eq:inf-act}
     \tilde a_{A} = g_{\varrho}\left(\tilde z_{A}, \tilde z'_{A}\right).
 \end{align}

Using the known transitions in the target latent domain, $\mathcal{Z}_{A} = \{(z_{A, i}, a_{A, i}, z'_{A,i})\}^{N_{A}}_{i=1}$, we train $g_{\varrho}$, a \gls{mlp}, to minimize the \gls{mse} between predicted and true agent actions:
\begin{align}\label{eq:idm-loss}
    \mathcal{L}_{\mathrm{IDM}}(\varrho) &= \frac{1}{N_{A}}\sum_{i=1}^{N_{A}}\left\|g_{\varrho}\left(z_{A,i}, z'_{A,i}\right)-a_{A,i}\right\|_2^2 .
\end{align}
 
Having obtained the transferred representations $\tilde z_{A}, \tilde z'_{A}$ from \eqref{eq:trans-obs} and the recovered actions $\tilde a_{A}$ from \eqref{eq:inf-act}, we form full transferred demonstrations in the target domain:
\begin{align}\label{eq:E2AD}
    \mathcal{Z}_{E\rightarrow A} = \{\left(\tilde z_{A,i}, \tilde a_{A,i}, \tilde z'_{A,i}\right)\}_{i=1}^{N_A}.
\end{align}

Note that $g_{\varrho}$ is fitted on agent latents $(z_A, z'_A)$ but applied to transferred latents $(\tilde z_A, \tilde z'_A)$. The adversarial term of \eqref{eq:disc_loss} pulls the two latent distributions together during joint training, but nothing enforces exact support overlap, so proxy actions for transferred pairs that fall outside the agent latent support are approximations whose error is not controlled. The confidence weighting of Section~\ref{sec:conf-design-ref} partially compensates: transferred transitions whose implied dynamics disagree with the target receive lower weight.
 
\subsection{Cross-Domain Confidence Weight Design}\label{sec:conf-design-ref}
To calibrate learning from expert demonstrations of varying suboptimality while also accounting for domain shift, we introduce the confidence weighting mechanism shown in Figure~\ref{fig:IDM}(b). Confidence weights rescale the adversarial loss adaptively, prioritizing reliable transferred demonstrations. First, using the transferred observations from \eqref{eq:E2AD}, we estimate the expert-to-agent transition distribution $P_{\mathrm{E \to A}}(\tilde z_{A}^\prime \mid \tilde z_{A}, \tilde a_{A})$. Second, using the agent's own transitions, we estimate the true agent transition distribution $P_{A}(z_{A}^\prime \mid z_{A}, a_{A})$.
 
We parameterize both conditional laws as diagonal Gaussians over the next latent,
\begin{align}\label{eq:gauss-heads}
P_{A}(\cdot\mid z,a) &= \mathcal{N}\!\big(\mu_A(z,a),\,\mathrm{diag}\,\sigma_A^2(z,a)\big), \notag\\
P_{\mathrm{E\to A}}(\cdot\mid z,a) &= \mathcal{N}\!\big(\mu_{\mathrm{E\to A}}(z,a),\,\mathrm{diag}\,\sigma_{\mathrm{E\to A}}^2(z,a)\big),
\end{align}
whose means and variances are produced by two small \gls{mlp} heads fitted by maximum likelihood on the agent rollout buffer and on the transferred buffer $\mathcal{Z}_{E\to A}$ respectively. Both conditionals are defined over the same next-latent variable and are evaluated at a common conditioning pair, so the divergence can be computed \emph{per transition} in closed form. For the $i$-th transferred transition we therefore obtain a scalar
\begin{align}\label{eq:dkl}
    D_{i}
    \;\triangleq\; D_{\mathrm{KL}}\!\left[P_{A}(\cdot \mid \tilde z_{A,i}, \tilde a_{A,i}) \,\big\|\, P_{\mathrm{E \to A}}(\cdot \mid \tilde z_{A,i}, \tilde a_{A,i})\right],
\end{align}
and we write $D_{\mathrm{E\to A}}$ for $D_i$ when the sample index is clear. Both heads are treated as fixed plug-in estimates during each discriminator update. We use the direction $D_{\mathrm{KL}}(P_A\|P_{\mathrm{E\to A}})$ because it penalizes a transferred model that assigns low probability to transitions that the target dynamics actually support.
 
The divergence between the learned target and transferred transition models provides a model-based measure of disagreement at each transferred state--action pair. A larger divergence indicates greater disagreement between these estimates, which may reflect dynamics mismatch as well as estimation error. We use this quantity to penalize the practical source-confidence score $r_E$, defined in Section~\ref{sec:demonstration_confidence}, and obtain a transfer-adjusted score:
\begin{align}\label{eq:confidence-weight}
    \hat r_A=\sigma\big(\mathrm{logit}( r_E)-\lambda_{\mathrm{KL}}\,D_{\mathrm{E\to A}}\big),
\end{align}

Here, $r_E\in[0,1]$ is the supplied or predicted source-confidence score, $\lambda_{\mathrm{KL}}\geq 0$ controls the divergence penalty, and $\sigma$ is the sigmoid function. In practice, $r_E$ is clipped to $[\epsilon,1-\epsilon]$ before applying the logit. For this clipped input, the adjustment can equivalently be written in odds form:
\[
\frac{\hat r_A}{1-\hat r_A}
=
\frac{r_E}{1-r_E}
\exp\!\left(-\lambda_{\mathrm{KL}}D_{E\to A}\right).
\]
Thus, the divergence penalty multiplicatively reduces the source-confidence odds. When $D_{E\to A}=0$ or $\lambda_{\mathrm{KL}}=0$, the adjusted score equals the clipped source score. For a fixed source score and $\lambda_{\mathrm{KL}}>0$, larger divergence produces a smaller adjusted score. This construction defines a divergence-penalized weighting rule. The exponential factor is not derived here as a likelihood ratio for target-domain optimality or transferability. Accordingly, $\hat r_A$ is interpreted as a transfer-adjusted score, without a claim of probabilistic calibration. The weight used in the discriminator objective is obtained by normalizing this score within each mini-batch:
\begin{align}\label{eq:norm_confidence_score}
  w_{\mathrm{conf}} = \frac{\hat r_A}{\hat\eta_{A}}, \quad \hat\eta_A=\tfrac{1}{m}\sum \hat r_A ,
\end{align}
where $m$ is the mini-batch size. Normalization gives the weights a batch mean of one and preserves the relative ordering of the adjusted
scores. Thus, $r_E$ is the source-confidence input, $\hat r_A$ is the transfer-adjusted score, and $w_{\mathrm{conf}}$ is the normalized training weight. Unlike a probability, $w_{\mathrm{conf}}$ may exceed one.

\begin{figure*}[t]
\begin{center}
\centerline{\includegraphics[width=0.85\textwidth]{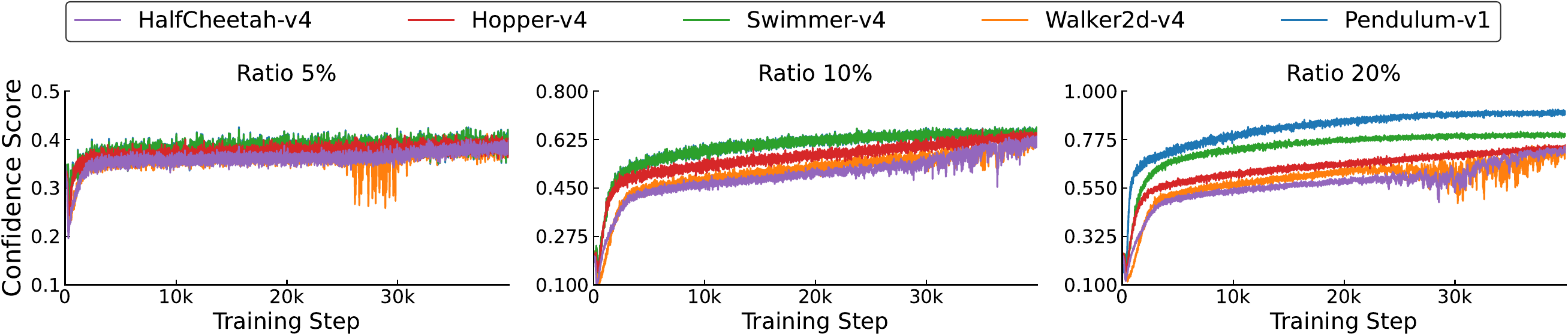}}
\caption{Evolution of the mini-batch mean transfer-adjusted score $\hat r_A$ before weight normalization, for transfer from \textit{Ant-v4} to each target environment. The panels use 5\%, 10\%, and 20\% confidence-labelled source demonstrations. The curves describe score dynamics, not policy return or probabilistic calibration.}
\label{fig:wconf}
\end{center}
\end{figure*}

Figure~\ref{fig:wconf} reports the mini-batch mean transfer-adjusted score $\hat r_A$ before the normalization that defines $w_{\mathrm{conf}}$, for confidence-labelled proportions of 5\%, 10\%, and 20\%. The curves describe the evolution of the weighting signal during training. An increase in this score does not by itself establish improved probabilistic calibration or higher policy return.

\textit{Properties of the normalized weights.}
Fix a batch of size $m$, confidences $r_i\in(0,1)$, finite divergences $D_i\geq0$, and $\lambda=\lambda_{\mathrm{KL}}\geq0$. Set
\[
q_i=\sigma(\mathrm{logit}(r_i)-\lambda D_i),\qquad
\bar q=m^{-1}\sum_iq_i,\qquad w_i=q_i/\bar q.
\]
\noindent\textbf{Lemma 1 (Normalization and Monotonicity).}
The weights satisfy $0<w_i\leq m$ and $m^{-1}\sum_iw_i=1$. Moreover,
\[
\frac{\partial q_i}{\partial D_i}=-\lambda q_i(1-q_i)\leq0.
\]
For equal source confidences, larger divergences give smaller weights within a batch.
 
\noindent\emph{Proof.}
Finite logits imply $0<q_i<1$. Since $\sum_jq_j\geq q_i$, we have $w_i=mq_i/\sum_jq_j\leq m$. Summing this expression gives mean one. Differentiating the sigmoid proves monotonicity, and division by the common positive mean preserves ordering. If both confidence and divergence are constant across samples, all weights equal one. A constant divergence alone does not generally cancel: for $D_i=c$,
\[
q_i=\frac{r_i e^{-\lambda c}}{1-r_i+r_i e^{-\lambda c}},
\]
whose denominator depends on $r_i$. Thus batch normalization does not imply that only the spread of divergence matters. \hfill$\square$
 
\noindent\textbf{Proposition 1 (Stability).}
For fixed source confidences, let $D_i,D'_i$ yield batch means $\bar q,\bar q'\geq\epsilon>0$. Then
\begin{align}
|w_i-w'_i| \leq{}&
\frac{\lambda}{4\epsilon}|D_i-D'_i| \notag\\
&+\frac{\lambda}{4\epsilon^2m}\sum_j|D_j-D'_j|.
\label{eq:weight-stability}
\end{align}
For fixed per-sample losses $|\ell_i|\leq L$, the weighted batch objectives differ by at most
$L m^{-1}\sum_i|w_i-w'_i|$.
 
\noindent\emph{Proof.}
The sigmoid derivative is at most $1/4$, hence
$|q_i-q'_i|\leq\lambda|D_i-D'_i|/4$ and
$|\bar q-\bar q'|\leq \lambda(4m)^{-1}\sum_j|D_j-D'_j|$.
Use
\[
\left|\frac{q_i}{\bar q}-\frac{q'_i}{\bar q'}\right|
\leq\frac{|q_i-q'_i|}{\bar q}
+\frac{q'_i|\bar q-\bar q'|}{\bar q\bar q'}
\]
with $q'_i\leq1$ and the lower bounds on both means. The loss bound follows by the triangle inequality. For the expert log-discriminator loss, boundedness requires discriminator outputs bounded away from zero. These are properties of the weights for a fixed batch; they are not a convergence or target-optimality guarantee for joint training. \hfill$\square$

\begin{algorithm}[t]
\caption{\FW training loop}
\label{alg:2cwail}
\begin{algorithmic}[1]
\REQUIRE Expert data $\mathcal{D}_E = \mathcal{D}^{\mathrm{c}}_E \cup \mathcal{D}^{\mathrm{u}}_E$; target trajectories $\mathcal{D}_A$; weights $\lambda_1,\lambda_2,\lambda_3,\lambda_{\mathrm{KL}}$
\STATE Pretraining: propagate oracle confidences from $\mathcal{D}^{\mathrm{c}}_E$ to $\mathcal{D}^{\mathrm{u}}_E$
\STATE Initialize $f_E, f_A, \mathcal{F}_\phi, \mathcal{F}_\vartheta, g_\varrho, D_\omega, \pi_{A,\theta}$
\FOR{each epoch}
    \STATE Collect agent rollouts with $\pi_{A,\theta}$; append to the agent buffer
    \STATE Encode: $z_E \!=\! f_E(s_E)$, $z_A \!=\! f_A(s_A)$ \hfill\COMMENT{Eq.~\eqref{eq:encoders}}
    \STATE Update $\psi,\xi$ by ascending the latent-transition objectives \hfill\COMMENT{Eqs.~\eqref{eq:adv-fwd},\eqref{eq:adv-rev}}
    \STATE Update $f_E, f_A, \mathcal{F}_\phi, \mathcal{F}_\vartheta$ on $\lambda_1\mathcal{L}_{\mathrm{cs}} + \lambda_2\mathcal{L}_{\mathrm{IDM}} + \lambda_4\mathcal{L}_{\mathrm{adapt}}$ \hfill\COMMENT{Eqs.~\eqref{eq:cs-loss},\eqref{eq:idm-loss},\eqref{eq:adv-fwd}}
    \STATE Transfer: $(\tilde z_A, \tilde z'_A) \!=\! (\mathcal{F}_\phi(z_E), \mathcal{F}_\phi(z'_E))$ \hfill\COMMENT{Eq.~\eqref{eq:trans-obs}}
    \STATE Recover proxy actions $\tilde a_A = g_\varrho(\tilde z_A, \tilde z'_A)$ \hfill\COMMENT{Eq.~\eqref{eq:inf-act}}
    \STATE Refit the density heads $P_A$, $P_{\mathrm{E\to A}}$ on their buffers \hfill\COMMENT{Eq.~\eqref{eq:gauss-heads}}
    \STATE Compute per-sample $D_i$ and weights $w_{\mathrm{conf}}$ \hfill\COMMENT{Eqs.~\eqref{eq:dkl}--\eqref{eq:norm_confidence_score}}
    \STATE Update $\omega$ by ascending $\mathcal{L}_{\mathrm{Disc}}$ on detached latents \hfill\COMMENT{Eq.~\eqref{eq:disc_loss}}
    \STATE Update $\theta$ with \gls{trpo} on $r(z_A,a_A,z'_A)$ \hfill\COMMENT{Eq.~\eqref{eq:disc_reward}}
\ENDFOR
\RETURN $\pi_{A,\theta}$
\end{algorithmic}
\end{algorithm}
 
\subsection{Agent Policy Learning}
Given the aligned latent observations, \FW optimizes an adversarial objective. For the agent policy to imitate the expert, latent transitions from the two policies must match in distribution. The agent policy $\pi_{A,\theta}$ is trained to fool a discriminator $D_{\omega}$ that distinguishes transferred expert-to-agent transitions from agent transitions. We reformulate the \gls{gail} objective by incorporating the cross-domain confidence score $w_{\mathrm{conf}}$ as a per-sample weight:
\begin{align}\label{eq:disc_loss}
\min_{\theta}\max_{\omega}\;\mathcal{L}_{\mathrm{Disc}} &=
\underbrace{
\mathbb{E}_{(\tilde z_{A},\tilde a_{A},\tilde z'_{A}) \sim \pi_{E\rightarrow A}}
\left[\, w_{\text{conf}} \cdot \log D_{\omega}(\tilde z_A,\tilde a_{A},\tilde z'_{A}) \,\right]
}_{\text{transferred policy term}}
\;\\ \notag
&+\;
\underbrace{
\mathbb{E}_{(z_A,a_A,z'_{A}) \sim {\pi_{A,\theta}}}
\left[\, \log\!\big(1 - D_{\omega}(z_A,a_A,z'_{A})\big) \,\right]
}_{\text{agent policy term}}.
\end{align}
Note that, unlike standard \gls{gail}, the discriminator operates on full latent transitions $(z,a,z')$ rather than state-action pairs, since the cross-domain signal we wish to expose is the transition dynamics itself. The agent policy is trained with \gls{trpo} until convergence, using the surrogate reward
\begin{align}\label{eq:disc_reward}
    r(z_A, a_{A},z'_{A}) =-\log{\left(1-D_{\omega}(z_A, a_{A},z'_{A})\right)}.
\end{align}

\subsection{Overall Objective Function of \FW}
The final loss combines three components: (1) the cycle-consistency loss $\mathcal{L}_{\mathrm{cs}}$ in \eqref{eq:cs-loss}, which enforces consistency of the expert-to-agent latent mapping; (2) the \gls{idm} loss $\mathcal{L}_{\mathrm{IDM}}$ in \eqref{eq:idm-loss}, which recovers proxy actions in the target environment; and (3) the adversarial loss $\mathcal{L}_{\mathrm{Disc}}$ in \eqref{eq:disc_loss}, which aligns latent transitions between the agent policy and the confidence-weighted transferred expert policy:
\begin{align}\label{eq:2cwail-loss}
    \mathcal{L}_{\mathrm{2CWAIL}} = \lambda_1\mathcal{L}_{\mathrm{cs}} + \lambda_2\mathcal{L}_{\mathrm{IDM}} + \lambda_3\mathcal{L}_{\mathrm{Disc}} + \lambda_4\mathcal{L}_{\mathrm{adapt}},
\end{align}
where $\mathcal{L}_{\mathrm{adapt}}$ collects the transition adversarial objectives \eqref{eq:adv-fwd}--\eqref{eq:adv-rev} of the latent adapters and $\lambda_1,\dots,\lambda_4$ balance the corresponding terms.
 
\paragraph{Which parameters receive which gradients.} The representation parameters $\{f_E, f_A, \mathcal{F}_{\phi}, \mathcal{F}_{\vartheta}\}$ are updated by $\lambda_1\mathcal{L}_{\mathrm{cs}} + \lambda_2\mathcal{L}_{\mathrm{IDM}} + \lambda_4\mathcal{L}_{\mathrm{adapt}}$; the latents entering the \gls{gail} discriminator $D_\omega$ are detached, so no gradient flows from $\mathcal{L}_{\mathrm{Disc}}$ into the encoders or adapters. The distinction matters: the adapters are shaped by the \emph{latent-transition} discriminators $D_{\psi},D_{\xi}$ of \eqref{eq:adv-fwd}--\eqref{eq:adv-rev}, which compare two fixed empirical distributions, whereas $D_\omega$ compares the transferred expert distribution against the \emph{current policy}. Were the encoders free to minimize $\mathcal{L}_{\mathrm{Disc}}$ as well, they could discard information from the latents and make the two transition distributions indistinguishable without achieving any alignment. The discriminator parameters $\omega,\psi,\xi$ maximize their respective objectives, the \gls{idm} parameters $\varrho$ minimize $\mathcal{L}_{\mathrm{IDM}}$, the density heads of \eqref{eq:gauss-heads} are fitted by maximum likelihood on their own buffers, and the policy parameters $\theta$ are updated by \gls{trpo} on the surrogate reward \eqref{eq:disc_reward}.

\section{Experiments}
We evaluate \FW on \textbf{Gymnasium MuJoCo} continuous-control benchmarks~\cite{ES-mujoco2012}: \textit{Ant-v4, HalfCheetah-v4, Swimmer-v4, Walker2d-v4, Hopper-v4}, and \textit{Pendulum-v1}. We ask: (1) \textit{Does \FW maintain strong performance under action-free and suboptimal demonstrations within the same domain?} (2) \textit{Does the proposed cross-domain confidence weighting improve target-domain performance under cross-domain, action-free, imperfect demonstrations?} (3) \textit{Which of the three modules accounts for the observed gains?}
 
\noindent \textbf{Task Setup.}~We evaluate in the six continuous-control environments listed above using the MuJoCo simulator, with five random seeds per configuration. To compare imitation quality consistently across tasks and baselines, we normalize the cumulative reward so that $1.0$ corresponds to the optimal policy \emph{of the environment being learned} and $0.0$ to a random policy; in the cross-domain setting this is the optimal policy of the \emph{target} environment, not of \textit{Ant-v4}.
For the cross-domain setting, \textit{Ant-v4} is the source domain and each of the five remaining environments serves as a target domain.
 
To construct demonstrations, we train an optimal policy $\pi^\star_E$ with \gls{trpo} and extract two intermediate (not fully trained) policies $\pi^1_E, \pi^2_E$ representing different demonstration qualities. We mix their trajectories so that transitions generated by $\pi^\star_E$ constitute one quarter of the demonstration set, making the mixture dominated by suboptimal behavior.  We run \gls{trpo} in all six environments. In the action-free setting the learner has no access to expert actions: it observes only state transitions $(s_E, s^\prime_E)$ and encodes them into the latent space. Proxy actions are inferred by an \gls{idm} trained in the target environment. All methods are then compared under identical data and evaluation protocols. Following the experimental annotation approach of~\cite{SUB-wu2019imitation}, we simulate partial confidence annotations using a pretrained probabilistic classifier. Its output $r_E(s_E)$ estimates membership in the designated expert source-policy component. These scores are supplied on 20\% of the source demonstrations, and a confidence predictor estimates the missing scores for the remaining subset, as described in Section~\ref{sec:demonstration_confidence}. The supplied and predicted scores are practical estimates rather than exact oracle posteriors. All compared reweighting methods receive the same supplied confidence annotations.

\noindent \textbf{Baselines.}~We compare \FW against three \gls{sota} confidence-based imitation learning methods: \gls{2iwil}~\cite{SUB-wu2019imitation}, \gls{icgail}~\cite{SUB-wu2019imitation}, and \gls{pngail}~\cite{EW-pngail-iclr2025}. These are the closest published methods to our setting in the sense that they also reweight suboptimal demonstrations from a confidence signal; they were designed for same-domain, action-labelled data, so the cross-domain comparison measures how far a same-domain confidence mechanism transfers when the dynamics change.

\noindent
\textbf{Implementation Details.}~
Policy optimization uses \gls{trpo}, with method-specific settings summarized in Table~\ref{tab:main-hyperparameters}. Main experiments use 5000 epochs. Ablation experiments use 500 epochs and five random seeds, with a rollout batch-size threshold of 5000 transitions per epoch, corresponding to approximately 2.5 million environment steps per run. The value-network learning rate is $10^{-4}$ for the main 2CWAIL configuration and $3\times10^{-4}$ for the baseline and ablation configurations. The auxiliary networks in the ablation implementation are multilayer perceptrons trained with Adam. Their architectures and optimization settings are listed in Table~\ref{tab:ablation-hyperparameters}. Additional implementation details, including network architectures and hyperparameter settings, are provided in Appendix~\ref{app:implementation}.

\subsection{Performance in In-domain Settings}\label{sec:indomain-ref}
\begin{figure*}[h]
\begin{center}
\centerline{\includegraphics[width=0.9\textwidth]{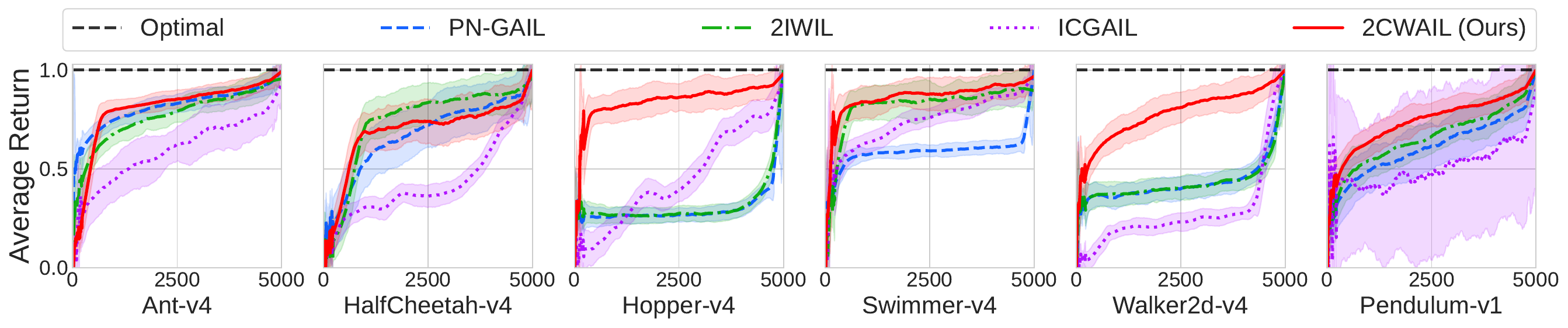}}
    \caption{Normalized average return of \FW versus baseline methods in the same-domain setting. The x-axis is the number of training epochs.}
    \label{fig:indomain}
\end{center}
\end{figure*}

Figure~\ref{fig:indomain} shows the average return of \FW compared with the baselines in the in-domain setting, where expert and agent share a domain. \FW matches or surpasses prior \gls{il} methods on all six tasks under imperfect, action-free demonstrations. On \textit{Ant-v4}, \textit{HalfCheetah-v4} and \textit{Walker2d-v4}, \FW converges faster and reaches a higher average return, improving by $2.00\%$ over \gls{2iwil}, $7.09\%$ over \gls{pngail}, and $13.88\%$ over \gls{icgail}. This indicates that calibrated confidence weighting helps the agent prioritize reliable expert behavior even without domain shift. On \textit{Hopper-v4} and \textit{Swimmer-v4} all methods perform well, but \FW exhibits lower variance across seeds. \textit{Pendulum-v1} is particularly sensitive to demonstration noise, and there \FW produces the smoothest learning curve and the highest final return. Overall, \FW retains strong, stable performance under action-free and suboptimal demonstrations within a single domain.
 
\subsection{Performance in Cross-domain Settings}\label{sec:crossdomain-ref}
\begin{figure*}[h]
\begin{center}
\centerline{\includegraphics[width=0.9\textwidth]{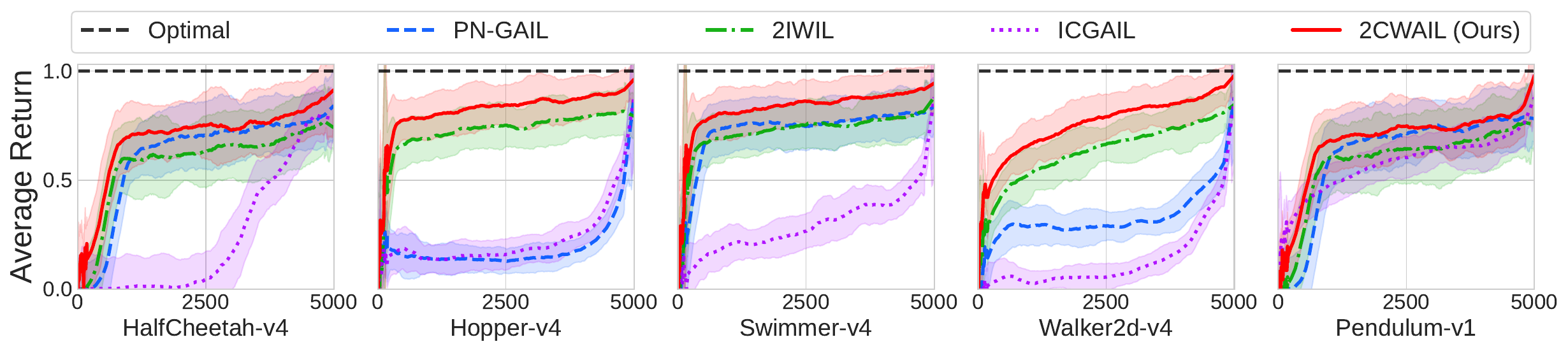}}
    \caption{Normalized average return in the target domain for \FW versus baseline methods in the cross-domain setting, with \textit{Ant-v4} as the source domain. The x-axis is the number of training epochs.}
 \label{fig:crossdomain_ant}
\end{center}
\end{figure*}

We next evaluate under action-free, imperfect demonstrations with domain mismatch; results appear in Figure~\ref{fig:crossdomain_ant}. Across all five target domains transferred from \textit{Ant-v4}, \FW approaches optimal target-domain performance faster than the baselines and remains stable even when the target dynamics differ substantially from the source.

\begin{figure*}[h]
\begin{center}
\centerline{\includegraphics[width=0.9\textwidth]{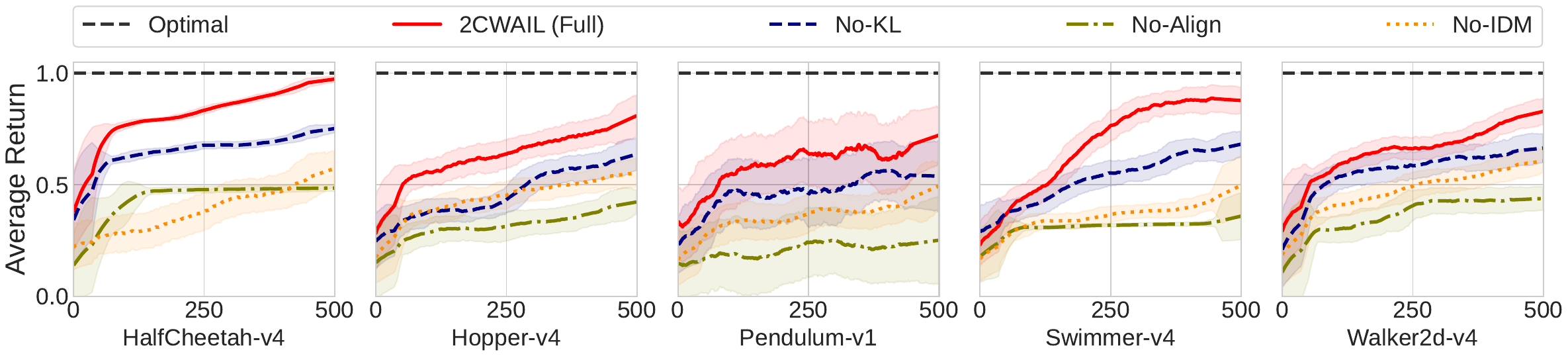}}
    \caption{Normalized average return of the ablation variants during training. The x-axis is the number of training epochs.}
    \label{fig:abla_re}
\end{center}
\end{figure*}

Quantitatively, on \textit{Hopper-v4}, \textit{Swimmer-v4} and \textit{Walker2d-v4}, \FW improves final normalized return by $37.39\%$ over \gls{pngail} and $30.67\%$ over \gls{icgail}. Averaged over all five target domains, \FW improves final normalized return by $28.6\%$ over the strongest baseline per task. These gains indicate that calibrated cross-domain weighting, applied on top of latent alignment and proxy-action recovery, yields more reliable imitation than in-domain confidence estimation transferred naively across domains.

\subsection{Ablation Study}
To quantify the contribution of each component of \eqref{eq:2cwail-loss}, we ablate across the five target environments \textit{HalfCheetah-v4, Hopper-v4, Swimmer-v4, Walker2d-v4} and \textit{Pendulum-v1}, with \textit{Ant-v4} as the source. For each environment, we train four variants over five random seeds ($100$ runs in total), each for $500$ epochs with $\approx 2.5M$ environment steps. The variants are: (i) \textbf{No-KL}, which disables \gls{kl}-based cross-domain confidence calibration by setting $\lambda_{\mathrm{KL}}=0$ in \eqref{eq:confidence-weight} while retaining latent alignment and the \gls{idm}; (ii) \textbf{No-Align}, which removes the latent adapters $\mathcal{F}_{\phi}$ and $\mathcal{F}_{\vartheta}$ so that the \gls{idm} operates on raw expert observations and the \gls{kl} divergence is computed in the input space rather than the latent space; and (iii) \textbf{No-IDM}, which bypasses proxy-action recovery by reusing agent actions as proxies for the transferred expert transitions, isolating the value of action recovery in the action-free setting.
 
Figure~\ref{fig:abla_re} reports normalized return for all variants. Among the three components, latent alignment contributes most: removing it (\textbf{No-Align}) costs $27.07\%$ of the full model's return, confirming that representation-level correspondence is the prerequisite for transfer between environments with different dynamics. Proxy-action recovery is second: \textbf{No-IDM} loses $15.53\%$, showing that recovering target-domain actions is what makes action-free demonstrations usable. The \gls{kl}-based confidence calibration accounts for a smaller margin, $2.15\%$.
 
The No-KL gap is the smallest of the three, and its ordering is consistent with the structure of the pipeline: latent alignment and proxy-action recovery remove the systematic component of the source--target mismatch, leaving the confidence term to act on the residual per-transition variation. We present this as an interpretation rather than a demonstrated mechanism, since we do not measure residual divergence directly. Accordingly, we treat confidence calibration as a supporting component of \FW rather than the dominant source of the empirical gains.
 
Finally, note that the ablation variants are trained for $500$ epochs, a shorter budget than the $5000$ epochs used in Sections~\ref{sec:indomain-ref} and~\ref{sec:crossdomain-ref}, and several curves in Figure~\ref{fig:abla_re} have not plateaued. The reported drops therefore reflect a combination of final performance and convergence speed within this budget, and should not be read as asymptotic gaps.

\subsection{Limitations}\label{sec:limitations}

We note the following limitations. First, the evaluation compares against three confidence-based methods and does not include a target-only learner, a dedicated \gls{lfo} baseline, or a cross-domain imitation baseline. The reported gains therefore establish that \FW outperforms same-domain confidence weighting under domain shift, but do not isolate the benefit of the source demonstrations beyond what the target trajectories alone provide.
 
Second, our experiments use low-dimensional state observations; the pixel-based setting, though a natural fit for the framework, is left to future work, and we make no claims about it here.
 
Third, \FW assumes access to full target-domain trajectories with actions and to oracle confidence labels on $20\%$ of the expert data. Both relax the fully unsupervised case, and the target-trajectory requirement in particular means \FW does not apply when only source data is available.
 
Fourth, under the noise levels and domain gaps we study, the confidence calibration module yields the smallest ablation gap of the three components; we therefore do not claim it is the dominant source of the reported gains, and characterizing the regime in which it becomes the binding constraint remains open. Because the ablations use a shorter training budget than the main comparisons, their percentage gaps are finite-budget effects rather than asymptotic separations.
 
\section{Conclusion}
We introduced \FW, a framework for \gls{il} from suboptimal, action-free demonstrations under cross-domain settings. Unlike prior confidence-based \gls{il} methods, which assume that expert and agent share transition dynamics, \FW combines cycle-consistent latent alignment, proxy-action recovery via an \gls{idm}, and a cross-domain confidence weighting module that penalizes source-confidence odds using estimated disagreement between transferred and target transition models. Across six MuJoCo continuous-control tasks, \FW matches or exceeds confidence-based baselines in-domain and improves final normalized return by $28.6\%$ on average over the strongest baseline per task under domain shift. Our ablation further identifies latent alignment as the dominant driver of cross-domain transfer, with proxy-action recovery second and confidence calibration providing a smaller, consistent margin -- a decomposition we hope will guide where future work on cross-domain \gls{il} from imperfect demonstrations invests effort.
 
\clearpage
\bibliographystyle{ACM-Reference-Format}
\bibliography{ref}
\clearpage
\newpage 
 
\appendix
 
\section{Overview}
This appendix provides the background material, derivations and implementation
details omitted from the main paper. Section~\ref{ap:rl} recalls the
reinforcement learning formulation and the occupancy measure representation
used throughout. Section~\ref{ap:latent_adap} expands on the transition
adversarial objective that trains the latent adapters of Section~\ref{sec:latent-ref}.
Section~\ref{ap:idm} details the \gls{idm} used to recover proxy actions, and
Section~\ref{ap:gail} recalls the \gls{gail} objective and relates it to the
confidence-weighted form adopted in \eqref{eq:disc_loss}. The full training
procedure is given in Algorithm~\ref{alg:2cwail} of the main text.
 
\section{Reinforcement Learning Preliminaries}\label{ap:rl}
We recall the standard \gls{mdp} formulation~\cite{RL-MDP-sutton1999between}. An
\gls{mdp} is a tuple $(\mathcal{S}, \mathcal{A}, \mathcal{P}, \mathcal{R}, \gamma)$,
where $\mathcal{S}=\{s^{1},\dots,s^{N}\}$ is the state space, $\mathcal{A}=\{a^{1},\dots,a^{M}\}$
is the action space, $\mathcal{P}$ is the transition kernel, $\mathcal{R}: \mathcal{S}\times\mathcal{A}\rightarrow\mathbb{R}$
is the reward function, and $\gamma\in(0,1)$ is the discount factor. We write
$\mathcal{A}(s)\subseteq\mathcal{A}$ for the actions admissible in state $s$.
Applying $a^{t}\in\mathcal{A}$ in state $s^{t}\in\mathcal{S}$ at time $t$ moves the
process to $s^{t+1}\in\mathcal{S}$ with probability $p(s^{t+1}\mid s^{t},a^{t})\in\mathcal{P}$.
 
A stochastic policy $\pi(a\mid s)$ is a density over actions given a state. Its
performance is assessed in the $\gamma$-discounted infinite-horizon setting, and
its expected return is
\begin{align}\label{eq:expect-reward}
    \mathbb{E}_{\pi}\!\left[R\left(s^{t}, a^{t}\right)\right]
    = \mathbb{E}\!\left[\sum_{t=0}^{\infty}\gamma^{t} R\left(s^{t}, a^{t}\right)\right],
    \qquad R\in\mathcal{R}.
\end{align}
Reinforcement learning algorithms maximize \eqref{eq:expect-reward}.
 
Imitation learning is more naturally phrased in terms of occupancy measures,
which are in one-to-one correspondence with policies. The occupancy measure
$\mu:\mathcal{S}\times\mathcal{A}\rightarrow\mathbb{R}$ of a policy $\pi$ is
\begin{align}\label{eq:unnorm-om}
    \mu_{\pi}\left(s,a\right) = \pi\left(a\mid s\right) \sum_{t=0}^{\infty}\gamma^{t}\,
    \mathrm{Pr}\!\left(s^{t}=s\mid \pi\right),
\end{align}
where $\mathrm{Pr}(s^{t}=s\mid\pi)$ is the density of state $s$ under $\pi$ at step
$t$. This is the unnormalized density of state--action pairs visited by $\pi$.
Following~\cite{RL-norm-occ-2008}, with
\[
\pi_{\mu}\left(a^{t}\mid s^{t}\right) \triangleq \frac{\mu\left(s^{t},a^{t}\right)}{\sum_{a^{t+1}}\mu\left(s^{t},a^{t+1}\right)},
\]
the normalized occupancy measure used by~\cite{SUB-wu2019imitation} is
\begin{align}\label{eq:norm-om}
    p(s,a) \triangleq (1-\gamma)\,\mu(s,a).
\end{align}
 
\section{Transition Adversarial Objective for the Latent Adapters}\label{ap:latent_adap}
Section~\ref{sec:latent-ref} introduces two transition-level adversarial
objectives, \eqref{eq:adv-fwd} and \eqref{eq:adv-rev}, alongside the
cycle-consistency loss \eqref{eq:cs-loss}. We comment on their role here.
 
The forward objective \eqref{eq:adv-fwd} trains the adapter $\mathcal{F}_{\phi}$
against a discriminator $D_{\psi}$ that sees pairs of consecutive latents. Matching
at the level of \emph{transitions} rather than individual latents is what makes the
objective informative for our setting: a per-state discriminator would be satisfied
by any adapter whose marginal output distribution matches the agent latent marginal,
including maps that scramble the temporal structure of a trajectory. Since the
quantity we ultimately transfer is a transition, and since the \gls{idm} of
Section~\ref{ap:idm} consumes consecutive latent pairs, the pairwise form is the
one that constrains the objects actually used downstream.
 
The reverse objective \eqref{eq:adv-rev} plays a symmetric role for the inverse
adapter $\mathcal{F}_{\vartheta}$, which would otherwise be constrained only by
\eqref{eq:cs-loss}. Because the cycle-consistency loss couples the two adapters,
leaving $\mathcal{F}_{\vartheta}$ unconstrained in distribution would let the pair
satisfy \eqref{eq:cs-loss} through an arbitrary invertible reparameterization.
Constraining both directions removes that freedom.
 
Note that $D_{\psi}$ and $D_{\xi}$ are distinct from the \gls{gail} discriminator
$D_{\omega}$ of \eqref{eq:disc_loss}: the former compare two fixed empirical latent
distributions and shape the representation, whereas the latter compares the
confidence-weighted transferred expert distribution against the current policy and
supplies the reward \eqref{eq:disc_reward}. Only $D_{\psi},D_{\xi}$ backpropagate
into the encoders and adapters.
 
\section{Inverse Dynamics Model}\label{ap:idm}
The \gls{idm} estimates the action most likely to have produced an observed
transition~\cite{idm-2,idm-1,LfO-minimizing-inverse-dynamics-disagreement-NIPS2019}.
In the forward direction, a transition function $f(\cdot)$ maps a state and an
action to the next state. The \gls{idm} learns an approximation of the inverse map.
 
In \FW the \gls{idm} operates in the \emph{latent} space rather than on raw
observations, since the transferred expert data is only available as latents:
\begin{align}\label{eq:idm-latent}
    \tilde a = g_{\varrho}\left(z, z'\right) \approx f^{-1}\!\left(z, z'\right),
\end{align}
where $g_{\varrho}$ is a \gls{mlp} with parameters $\varrho$. Given the $N_A$
target-domain transitions $\mathcal{Z}_{A}=\{(z_{A,i}, a_{A,i}, z'_{A,i})\}_{i=1}^{N_A}$
obtained by encoding $\mathcal{D}_A$, the model is fitted by minimizing the \gls{mse}
between predicted and executed actions, which is \eqref{eq:idm-loss} of the main text:
\begin{align}\label{eq:idm-appendix}
    \mathcal{L}_{\mathrm{IDM}}(\varrho)
    = \frac{1}{N_{A}}\sum_{i=1}^{N_{A}}\left\|g_{\varrho}\!\left(z_{A,i}, z'_{A,i}\right)-a_{A,i}\right\|_2^2
    = \frac{1}{N_{A}}\sum_{i=1}^{N_{A}}\left\|\tilde a_{A,i}-a_{A,i}\right\|_2^2 .
\end{align}
Training uses only target-domain data, where actions are observed. At transfer time
the same network is applied to the transferred pairs $(\tilde z_A,\tilde z'_A)$ to
produce the proxy actions of \eqref{eq:inf-act}; the support caveat discussed in
Section~\ref{sec:idm-ref} applies.
 
\section{Generative Adversarial Imitation Learning}\label{ap:gail}
\begin{figure}[t]
\begin{center}
\centerline{\includegraphics[width=\columnwidth]{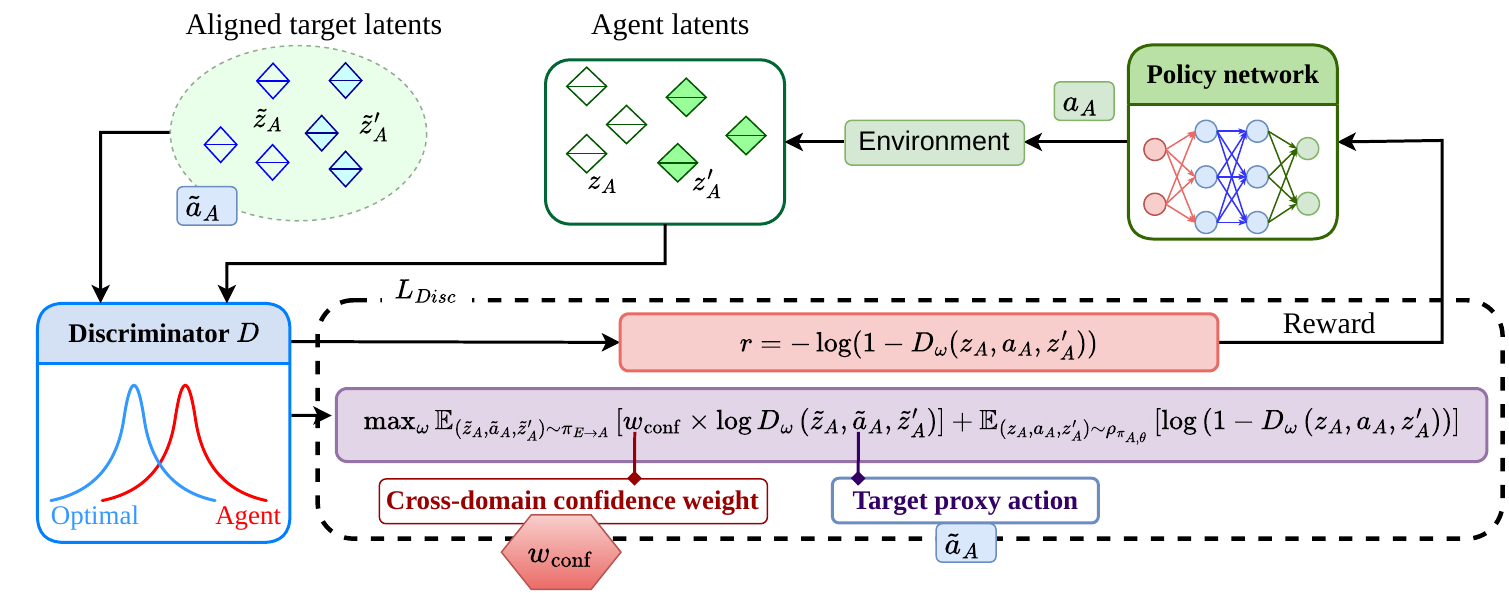}}
\caption{The \gls{gail} module as instantiated in \FW: the discriminator receives
the confidence-weighted transferred expert transitions and the agent's own
transitions, and supplies the surrogate reward \eqref{eq:disc_reward}.}
\label{fig:gailo}
\end{center}
\end{figure}
 
The goal of \gls{il} is to train an agent to act as effectively as an expert from
demonstrations alone, without access to the reward function. \gls{gail}~\cite{GAIL-ho2016generative}
casts this as occupancy-measure matching solved by adversarial training, which
scales to continuous control.
 
Given expert demonstrations from an unknown policy $\pi_E$, the agent learns a policy
$\pi_{A,\theta}$ whose occupancy measure
$\mu_{\pi_{A,\theta}}(s_{A},a_{A}) = \pi_{A,\theta}(a_{A}\mid s_{A})\sum_{t=0}^{\infty}\gamma^{t}\mathrm{Pr}(s^{t}_{A}=s_{A}\mid\pi_{A,\theta})$
matches the expert occupancy
$\mu_{\pi_{E}}(s_{E},a_{E}) = \pi_{E}(a_{E}\mid s_{E})\sum_{t=0}^{\infty}\gamma^{t}\mathrm{Pr}(s^{t}_{E}=s_{E}\mid\pi_{E})$.
A discriminator $D_{\omega}(s,a)$ is trained to separate expert pairs from
agent-generated pairs, while $\pi_{A,\theta}$ is trained to make the two
indistinguishable. Minimizing the Jensen--Shannon divergence between the two
occupancy measures corresponds to the saddle-point problem
\begin{align}\label{eq:gail-standard}
    \min_{\theta}\max_{\omega}\;
    \mathbb{E}_{(s,a)\sim p^{\star}}\!\left[\log D_{\omega}(s,a)\right]
    + \mathbb{E}_{(s,a)\sim p_{\theta}}\!\left[\log\!\left(1-D_{\omega}(s,a)\right)\right],
\end{align}
where $p^{\star}$ and $p_{\theta}$ are the normalized occupancy measures
\eqref{eq:norm-om} of the optimal policy $\pi^{\star}$ and of the agent policy
$\pi_{A,\theta}$ respectively.
 
\FW departs from \eqref{eq:gail-standard} in two ways, both visible in
\eqref{eq:disc_loss} and illustrated in Figure~\ref{fig:gailo}. First, the
discriminator consumes full latent transitions $(z,a,z')$ instead of state--action
pairs, because the signal that distinguishes the two domains is the transition
dynamics. Second, the expert term is reweighted per sample by the cross-domain
confidence score $w_{\mathrm{conf}}$ of \eqref{eq:norm_confidence_score}, so that
transferred transitions that are either suboptimal or poorly transferable contribute
less to the discriminator and hence to the surrogate reward.

\section{Implementation Details}
\label{app:implementation}

We summarize the network architectures, optimization settings, and training budgets for the main experiments and ablation study. Table~\ref{tab:main-hyperparameters} reports the main-experiment configurations for \FW and the confidence-based baselines, while Table~\ref{tab:ablation-hyperparameters} provides the architecture, optimization, and numerical settings for the ablation experiments. Network widths refer to hidden layers and exclude input and output dimensions.

Policy optimization uses \gls{trpo}. The main experiments run for 5000 epochs, whereas the ablation experiments run for 500 epochs across five random seeds. Both configurations use a rollout collection threshold of 5000 transitions per epoch; this threshold is distinct from the auxiliary-network minibatch size. In the ablation study, policy evaluation is performed every 10 epochs using three episodes per checkpoint. The shorter ablation budget measures component effects within a fixed training horizon and does not establish differences in asymptotic performance.

\begin{table}[h]
\centering
\caption{Hyperparameter settings used in the main experiments.
Baselines comprise 2IWIL, IC-GAIL, and PN-GAIL.
}
\label{tab:main-hyperparameters}
\begin{tabular}{lcc}
\toprule
Hyperparameter & 2CWAIL & Baselines \\
\midrule
Training epochs & 5000 & 5000 \\
Rollout batch-size threshold & 5000 & 5000 \\
Value-network learning rate & $10^{-4}$ & $3\times10^{-4}$ \\
Policy/value hidden-width argument & 128 & 128 \\
Latent dimension $d$ & 32 & --- \\
Alignment coefficient & $10^{-2}$ & --- \\
Cycle-consistency coefficient & $10^{-3}$ & --- \\
Divergence coefficient $\lambda_{\mathrm{KL}}$ & 0.5 & --- \\
Discount factor $\gamma$ & 0.995 & 0.995 \\
GAE parameter $\tau$ & 0.97 & 0.97 \\
TRPO maximum KL divergence & $10^{-2}$ & $10^{-2}$ \\
TRPO damping coefficient & $10^{-1}$ & $10^{-1}$ \\
Demonstration sample-size argument & 2000 & 2000 \\

Configured random seed & 1111 & 1111 \\
\bottomrule
\end{tabular}
\end{table}

\begin{table*}[h]
\centering
\caption{Hyperparameter settings used in the 2CWAIL ablation
experiments.}
\label{tab:ablation-hyperparameters}
\begin{tabular}{ll}
\toprule
Hyperparameter & Value \\
\midrule
\multicolumn{2}{l}{\textit{Training and evaluation}} \\
Training epochs & 500 \\
Rollout batch-size threshold & 5000 transitions \\
Source/target auxiliary batch sizes
    & $\min(1024,\text{available samples})$ each \\
Random seeds & 1111, 2222, 3333, 4444, 5555 \\
Evaluation interval & 10 epochs\\
Evaluation episodes per checkpoint & 3 \\
Policy optimizer & TRPO \\
Auxiliary-network optimizer & Adam \\
Encoder/adapter learning rate & $10^{-3}$ \\
IDM learning rate & $10^{-3}$ \\
Transition-model learning rate & $10^{-3}$ \\
Discriminator learning rate & $10^{-3}$ \\
Value-network learning rate & $3\times10^{-4}$ \\
Value-update minibatch partitions per epoch & 30 \\
\midrule
\multicolumn{2}{l}{\textit{Network architecture}} \\
Latent dimension $d$ & 32 \\
Encoder hidden widths & $(256,128)$ \\
Forward/reverse adapter hidden width & 128 \\
IDM hidden widths & $(256,128)$ \\
Transition mean-head hidden widths & $(256,128)$ \\
Transition log-variance-head hidden widths & $(256,128)$ \\
Transition-discriminator hidden widths & $(256,128)$ \\
Auxiliary-network hidden activation & ReLU \\
Policy/value hidden-width argument & 100 \\
\midrule
\multicolumn{2}{l}{\textit{Loss coefficients and numerical settings}} \\
Cycle-consistency coefficient & $10^{-3}$ \\
Divergence coefficient $\lambda_{\mathrm{KL}}$ & 0.5 \\
Entropy coefficient & 0.05 \\
Confidence-weight normalization & Division by batch mean \\
Source-score clipping interval & $[10^{-6},1-10^{-6}]$ \\
Minimum normalization denominator & $10^{-6}$ \\
Transition log-variance clipping interval & $[-10,5]$ \\
Discriminator targets: transferred/agent & 0.05 / 0.95 \\
\midrule
\multicolumn{2}{l}{\textit{TRPO settings}} \\
Discount factor $\gamma$ & 0.995 \\
GAE parameter $\tau$ & 0.97 \\
Maximum KL divergence & $10^{-2}$ \\
Maximum conjugate-gradient iterations & 10 \\
Conjugate-gradient squared-residual tolerance & $10^{-10}$ \\
Maximum line-search backtracking steps & 10 \\
Line-search shrinkage factor & 0.5 \\
Line-search acceptance-ratio threshold & 0.1 \\
\bottomrule
\end{tabular}
\end{table*}
 
\end{document}